\documentclass[letterpaper]{article} 
\usepackage[preprint]{aaai2027}  
\usepackage[hyphens]{url}  
\usepackage{graphicx} 
\usepackage{natbib}  
\usepackage{caption} 
\usepackage{algorithmic}
\usepackage{amsmath,amssymb,amsfonts}
\usepackage{textcomp}
\usepackage{pifont}
\usepackage{color}
\usepackage{xcolor}
\usepackage{colortbl}
\usepackage{bm}
\usepackage{underscore}
\usepackage{makecell}
\usepackage{booktabs}
\usepackage{multirow}

\usepackage{listings}
\usepackage{placeins}

\DeclareCaptionStyle{ruled}{labelfont=normalfont,labelsep=colon,strut=off} 
\title{Simulating the Patient, Not Just the Population: Aligning Autoregressive Patient Simulators for Clinical Faithfulness}
\author{
    Guanglin Zhou\textsuperscript{\rm 1}\corresponding,
    Chaiquan Li\textsuperscript{\rm 2},
    Jinghui Liu\textsuperscript{\rm 3},
    Sebastiano Barbieri\textsuperscript{\rm 1,\rm 4}\corresponding
}
\affiliations{
    \textsuperscript{\rm 1}The University of Queensland, Australia\hspace{6mm}
    \textsuperscript{\rm 2}The University of Auckland, New Zealand \\
    \textsuperscript{\rm 3}CSIRO, Australia\hspace{6mm}
    \textsuperscript{\rm 4}The University of New South Wales, Australia\\
    \{guanglin.zhou, s.barbieri\}@uq.edu.au \hspace{5mm} chaiquan.li@auckland.ac.nz \hspace{5mm} jinghui.liu@csiro.au
}

\begin{document}

\maketitle

\begin{abstract}
Autoregressive patient simulators can match population-level electronic health record statistics while generating clinically inappropriate individual trajectories, e.g., giving a blood thinner to a patient with active bleeding or assigning a pregnancy-related diagnosis to a male patient. Post-hoc language-model auditing can identify and filter such outputs but leaves the underlying generator unchanged. Guided by clinical feedback, we focus on three complementary dimensions of patient-level clinical faithfulness: patient-context grounding, diagnosis--treatment coherence, and demographic validity. We introduce \textbf{CLiPS}, a generator-level framework that combines a continuous embedding prefix derived from early clinical text, knowledge-guided fine-tuning on clinically selected trajectories, and deterministic masking of predefined demographic conflicts during decoding. We further introduce a scalable evaluation protocol combining quantitative measures with multi-LLM assessments, selected judgments from which are checked against blinded medical review. On MIMIC-IV, CLiPS exhibits patient-specific context grounding, improves diagnosis--treatment coherence, and reduces demographic conflicts while preserving distributional realism and measured privacy risk. Together, these results show that patient-level clinical faithfulness can be improved within the generator, beyond post-hoc trajectory selection. 
\end{abstract}

\begin{links}
    \link{Code}{https://github.com/jameszhou-gl/CLiPS}
\end{links}

\section{Introduction}
Electronic health records (EHRs) represent longitudinal patient care through heterogeneous observations, including demographics, diagnoses, laboratory measurements, medications, procedures, and clinical text describing presenting complaints and medical history~\cite{johnson2016mimic,johnson2023mimic}. Autoregressive patient simulators (APS) serialize these observations into event sequences and model their temporal dependencies with Transformer architectures~\cite{vaswani2017attention}. Such models can synthesize patient cohorts from minimal demographic prefixes~\cite{theodorou2023synthesize,zhou2025hisgt} or forecast subsequent clinical events from observed patient information~\cite{renc2024zero,kraljevic2024foresight,shmatko2025learning}. Prospective patient-trajectory generation has also been proposed as a component of digital health twins, where models condition on an individual’s observed state to simulate plausible subsequent clinical courses~\cite{liu2025conditional}. Such uses ultimately extend to counterfactual questions about alternative treatments, linking patient simulation to treatment-effect estimation~\cite{zhou2022cycle,zhou2023meta}.

Most APS, however, are selected and evaluated primarily using population-level criteria, such as marginal event frequencies, temporal statistics, distributional similarity, and performance on predefined tasks. These properties are necessary for aggregate realism, but they do not establish patient-level clinical faithfulness. A simulator can reproduce cohort statistics while prescribing a blood thinner event to a patient with active bleeding or assigning a pregnancy-related diagnosis to a male patient. Population-level realism therefore does not guarantee that an individual generated trajectory is clinically credible for the patient it is intended to simulate.

Recent work has begun to expose this gap. Coogee shows that statistically realistic trajectories can contain clinically implausible relationships and uses a language-model auditor to retain higher-quality outputs after generation~\cite{zhou2026coogee}. Although this improves the selected simulated cohort, it leaves the generator unchanged: additional patient context cannot influence generation, and implausible trajectories must be handled through external-model assessment and rejection. This motivates a complementary question: \emph{can patient-level clinical faithfulness be incorporated into the generation process itself?}

Guided by clinical feedback, we focus on three complementary dimensions of patient-level clinical faithfulness. \emph{Patient-context grounding} asks whether generated diagnoses reflect the patient's presenting complaint and medical history. \emph{Diagnosis--treatment coherence} asks whether medications are supported by plausible diagnoses and whether conditions that normally require medication receive appropriate treatment. \emph{Demographic validity} asks whether generated events are consistent with known age and sex. These dimensions do not exhaust clinical faithfulness; instead, they capture bounded and measurable patient-level properties that are not guaranteed by matching cohort statistics.

We introduce \textbf{CLiPS}
(\textbf{CLi}nically-faithful \textbf{P}atient \textbf{S}imulation), which addresses these dimensions at the conditioning, learning, and decoding stages of the generator. First, a context adapter represents early clinical text as a continuous embedding prefix for structured-event generation, exposing patient-specific information beyond the demographic prefix. Second, knowledge-guided supervised fine-tuning shifts the generator toward trajectories selected using an external biomedical knowledge graph~\cite{chandak2023building,zhou2023lima}. Third, demographic-constrained decoding masks predefined age- and sex-incompatible events, deterministically preventing the corresponding conflicts.

Patient-level clinical faithfulness is difficult to evaluate: quantitative measures capture predefined aspects, but many clinical relationships require medical judgment, and exhaustive medical review does not scale. We therefore introduce a scalable evaluation protocol that combines quantitative measures with blinded multi-LLM assessments.
Because the reliability of foundation models varies across domains, including medicine~\cite{han2024how}, we check the LLM assessments against blinded medical review.
On MIMIC-IV, CLiPS exhibits patient-specific context grounding and, without post-hoc auditing, improves diagnosis--treatment coherence and demographic validity relative to raw and audited sequence simulators, with the clearest gains in treatment coverage. Constrained decoding eliminates all rule-covered demographic conflicts, and the improvements do not degrade distributional realism or increase measured privacy risk. Although real trajectories remain stronger in clinical coherence, these results show that patient-level faithfulness can be improved within the generator, beyond selecting among completed trajectories.

Our main contributions are as follows:
\begin{itemize}
    \item
    We formulate patient-level clinical faithfulness as a generator-level objective for autoregressive patient simulation, beyond population realism and post-hoc auditing.

    \item
    We introduce \textbf{CLiPS}, aligning generation through clinical-text conditioning, knowledge-guided fine-tuning and demographic-constrained decoding, with a scalable and clinically checked evaluation protocol.

    \item
    We demonstrate on MIMIC-IV that CLiPS grounds generation in patient context and improves diagnosis--treatment coherence and demographic validity, while preserving distributional realism and measured privacy risk.
\end{itemize}

\section{Related Work}
\paragraph{Autoregressive Patient Simulation.}
Early approaches to patient simulation used generative adversarial networks and variational autoencoders~\cite{choi2017generating,torfi2020corgan,zhang2021synteg,biswal2021eva,Zhou2025-tai-survey}. These methods enabled privacy-oriented data analysis but commonly relied on restricted vocabularies, aggregated representations, or dimensionality reduction, limiting their ability to represent sparse, high-dimensional longitudinal trajectories. More recent approaches model EHRs autoregressively as sequences of medical events. HALO generates high-dimensional longitudinal records~\cite{theodorou2023synthesize}; HiSGT incorporates hierarchical and semantic relationships among medical codes~\cite{zhou2025hisgt}; and Coogee scales generation to nearly 32,000 event types~\cite{zhou2026coogee}. A parallel line of work conditions on observed patient histories to forecast future diagnoses, outcomes, or event sequences, including Foresight~\cite{kraljevic2024foresight}, ETHOS~\cite{renc2024zero}, Delphi~\cite{shmatko2025learning}, and Curiosity~\cite{waxler2025generative}. Evaluation primarily emphasizes population-level realism or performance on selected outcomes. These measures do not directly establish whether a complete sampled trajectory is clinically appropriate for the simulated patient.

\paragraph{Clinical Validity and Faithfulness.} Prior work promotes clinical validity through rule-based generation, representational constraints, or post-hoc assessment. Synthea encodes clinical guidelines directly into generation, so records are valid by construction, but do not reflect the statistical complexity of real-world care~\cite{walonoski2018synthea}. Data-driven simulators instead impose structural constraints on their output representations. Atomic tokenization avoids invalid codes created through subword recombination~\cite{renc2024zero,zhou2026coogee}, and constrained sampling restricts laboratory tokens to valid quantile bins. These mechanisms ensure structural validity but do not establish semantic faithfulness, such as whether a generated medication is plausibly supported by the diagnoses in the same trajectory. Coogee addresses this limitation by applying a language-model auditor after generation and retaining trajectories that satisfy a clinical-consistency threshold~\cite{zhou2026coogee}. Although auditing improves the retained cohort, it does not change the generator's conditional distribution. ConSequence enforces logical rules inside the generator, guaranteeing that sampled sequences satisfy a specified rule set~\cite{theodorou2024consequence}. CLiPS likewise constrains generation rather than filtering it, but targets three dimensions at once: a demographic mask enforces hard age- and sex-incompatibilities, while context conditioning and knowledge-guided fine-tuning shift the learned distribution rather than restrict its support.

\paragraph{Multimodal EHR Modeling.}
EHRs are naturally multimodal. Structured codes provide standardized representations of diagnoses, treatments, laboratory measurements, and procedures, whereas clinical notes contain presenting complaints, medical history, and clinician interpretations that may not be captured in structured tables. Existing multimodal approaches integrate these sources in different ways. DT-GPT serializes temporal EHR observations for clinical trajectory forecasting~\cite{makarov2025large}, whereas EHR-KnowGen maps clinical events and notes through language-model encodings and soft prompts for diagnosis generation~\cite{niu2024ehr}. These approaches benefit from pretrained language representations but can be inefficient for long, high-dimensional event sequences and have primarily targeted selected diagnoses or relatively short prediction horizons. Foresight instead uses named-entity recognition and concept linking to transform clinical text into coded biomedical concepts, which are combined with structured patient information in a generative Transformer~\cite{kraljevic2024foresight}. This produces compact patient timelines, but information not retained by the concept-extraction pipeline is unavailable to the generator. In contrast, CLiPS preserves structured medical events as the autoregressive output space while encoding early clinical text as a continuous conditioning prefix.

\begin{figure*}[!tbh]
\centering
\includegraphics[width=0.9\linewidth,keepaspectratio]{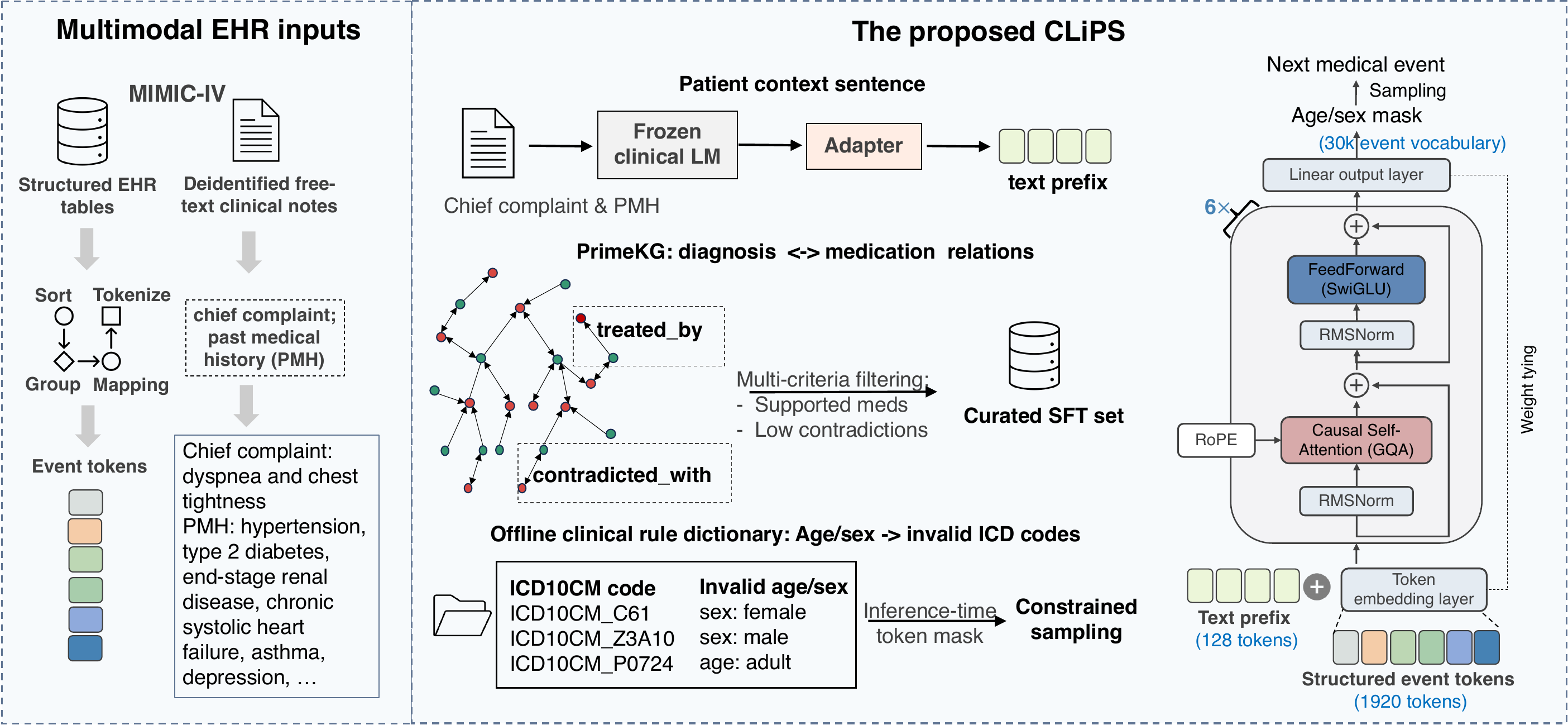}
\caption{
\textbf{Overview of CLiPS.} Early chief complaint and past medical history are encoded by frozen BioClinicalBERT and a trainable adapter and projection into continuous prefix states. Structured-event tokens are embedded separately and concatenated with this prefix before the causal Transformer. After training on the full multimodal cohort, the generator is fine-tuned on admissions selected from an external knowledge graph PrimeKG. During inference, the recorded age and sex index a static conflict dictionary that masks incompatible diagnosis and procedure tokens in the next-event distribution before sampling.
}
\label{fig:overview}
\end{figure*}

\section{Methodology}
\subsection{Problem Formulation}
\label{sec:problem_formulation}

Let $\mathcal{D}=\{(\bm{g}_i,\bm{c}_i,\bm{e}_i)\}_{i=1}^{N}$ denote a training set of $N$ eligible hospital admissions. For admission $i$, $\bm{g}_i$ is the demographic prefix, $\bm{c}_i$ is the patient-context text, and $\bm{e}_i=(e^i_1,\ldots,e^i_{T_i})$ is the subsequent medical event sequence. Each event $e^i_t$ belongs to a shared vocabulary $\mathcal{E}$ containing medical concepts and sequence-boundary tokens.
CLiPS models the conditional distribution of structured trajectories autoregressively: 
$    p_{\theta}(\bm{e}_i\mid\bm{g}_i,\bm{c}_i) = \prod_{t=1}^{T_i} p_{\theta}\left(e^i_t \mid \bm{g}_i,\bm{c}_i,\bm{e}^i_{<t}\right)$, where $\theta$ denotes all trainable parameters. The model is trained by minimizing the negative log-likelihood:
\begin{equation}
\label{eq:clips_nll}
\mathcal{L}_{\mathrm{NLL}}(\theta)
=
-
\sum_{i=1}^{N}
\sum_{t=1}^{T_i}
\log
p_{\theta}
\left(
e^i_t
\mid
\bm{g}_i,\bm{c}_i,\bm{e}^i_{<t}
\right).
\end{equation}
Population-level realism measures whether generated cohorts reproduce aggregate EHR statistics, whereas patient-level clinical faithfulness concerns whether each trajectory is appropriate for its conditioning patient. Likelihood training alone does not guarantee such faithfulness. CLiPS therefore targets context grounding, diagnosis--treatment coherence, and demographic validity through patient-context conditioning, knowledge-guided fine-tuning, and demographic-constrained decoding, respectively, aligning the generator rather than filtering its outputs post hoc.

\subsection{Multimodal EHR Representation}
\label{sec:multimodal_input}
CLiPS represents each admission using two complementary modalities: a discrete sequence constructed from structured EHR tables and continuous context extracted from early clinical text. The structured sequence is the generation target, whereas the clinical text provides patient-specific conditioning information.
We serialize diagnoses, procedures, medications, and laboratory observations into an admission-level sequence over a shared atomic vocabulary. Laboratory values are quantized and paired with their laboratory identifiers, while discretized time-gap tokens preserve temporal intervals between events. Each sequence begins with a demographic prefix encoding age, sex, and admission year, and ends with a record-boundary or mortality token.

\subsection{The Proposed CLiPS}
\label{sec:clips}
As illustrated in Figure~\ref{fig:overview}, CLiPS aligns a decoder-only patient generator at three stages. Context grounding introduces patient-specific information at the model input, knowledge-guided fine-tuning shifts the learned trajectory distribution, and demographic-constrained decoding restricts incompatible outputs. The generator is first trained on the complete multimodal training set and then fine-tuned on the clinically selected subset; decoding constraints are applied only during generation.

\paragraph{Context-Grounded Conditioning.}
\label{sec:context_grounding}
Prior patient simulators commonly condition only on structured demographics and cannot use patient-specific narrative information absent from the structured prefix~\cite{theodorou2023synthesize,zhou2025hisgt,zhou2026coogee}. CLiPS instead represents the patient context as a continuous prefix while retaining structured medical events as the sole prediction target, leaving the event vocabulary and output space unchanged. Prepending continuous prompts or context tokens is an established way to condition Transformers on auxiliary information~\cite{li2021prefix,zhou2024hcvp,zhou2026small}.
For each admission, \texttt{Qwen3-4B} constructs, from the discharge summary with the largest \texttt{note_seq}, a short paragraph restricted to chief complaint, past medical history, and recorded sex. The prompts exclude discharge diagnoses, laboratory results, imaging, procedures, medications, timing, and hospital-course details, and CLiPS receives only the resulting paragraph rather than the source summary. The context is therefore retrospectively constructed but content-restricted to avoid information leakage.
Let $\bm{c}_i$ denote the resulting context text for admission $i$. A frozen BioClinicalBERT encoder~\cite{alsentzer2019publicly} produces contextual token representations:
\begin{equation}
\label{eq:text_encoder}
\bm{R}_i
=
\mathrm{Enc}_{\phi}(\bm{c}_i)
\in
\mathbb{R}^{L_i\times d_{\mathrm{text}}},
\end{equation}
where $L_i$ is the context length and $d_{\mathrm{text}}=768$. A trainable position-wise residual adapter refines these representations:
\begin{equation}
\label{eq:text_adapter}
\widetilde{\bm{R}}_i
=
\mathrm{LN}
\left(
\bm{R}_i
+
\sigma(\bm{R}_i\bm{W}_1)\bm{W}_2
\right),
\end{equation}
where
$\bm{W}_1\in\mathbb{R}^{d_{\mathrm{text}}\times d_{\mathrm{ff}}}$,
$\bm{W}_2\in\mathbb{R}^{d_{\mathrm{ff}}\times d_{\mathrm{text}}}$,
$d_{\mathrm{ff}}=1536$, and $\sigma$ is the GELU activation. Dropout is omitted from the notation for clarity. The adapted representations are then projected into the decoder space:
\begin{equation}
\label{eq:text_projection}
\bm{Z}_i
=
\widetilde{\bm{R}}_i\bm{P}_{\mathrm{sem}}
\in
\mathbb{R}^{L_i\times d_{\mathrm{model}}},
\end{equation}
where
$\bm{P}_{\mathrm{sem}}
\in
\mathbb{R}^{d_{\mathrm{text}}\times d_{\mathrm{model}}}$
is trainable.
Following Coogee~\cite{zhou2026coogee}, each vocabulary token $v\in\mathcal{E}$ additionally carries a frozen clinical-language-model embedding $\bm{s}_v$ of its textual description. Its decoder embedding is
\begin{equation}
\label{eq:event_embedding}
\bm{E}(v)
=
\bm{E}_{\mathrm{id}}(v)
+
\bm{s}_v\bm{P}_{\mathrm{sem}},
\end{equation}
where $\bm{E}_{\mathrm{id}}(v)$ is a learned token embedding. Sharing $\bm{P}_{\mathrm{sem}}$ provides a common semantic interface through which the patient narrative and event descriptions enter the decoder.
At generation step $t$, the causal Transformer receives
\begin{equation}
\label{eq:decoder_input}
\left[
\bm{Z}_i
\,;\,
\bm{E}(\bm{g}_i)
\,;\,
\bm{E}(\bm{e}^i_{<t})
\right],
\end{equation}
where $[\,;\,]$ denotes sequence concatenation. Structured-event positions attend to the complete context and demographic prefixes, but not to future events. The context prefix $\bm{Z}_i$ conditions generation and is excluded from the prediction targets in Eq.~\ref{eq:clips_nll}.

\paragraph{Knowledge-Guided Supervised Fine-Tuning.}
\label{sec:knowledge_guided_sft}
Maximum-likelihood training reproduces the empirical training distribution, including admissions with sparse structured information, incomplete documentation, or locally inconsistent coding. We therefore introduce a data-centric alignment stage~\cite{zhou2023lima}: supervised fine-tuning on a curated subset $\mathcal{D}_{\mathrm{align}}\subset\mathcal{D}$. The aim is not to define clinical correctness exhaustively, but to concentrate supervision on trajectories that are structurally informative and coherent under external biomedical knowledge. 
We first retain admissions containing more than 100 structured clinical events and at least one diagnosis. Then diagnoses and medications are mapped to PrimeKG~\cite{chandak2023building}. Among admissions with at least three mapped medications, we exclude those for which at least half of the mapped medications have a contraindication relation with any recorded diagnosis. We then retain the top quartile according to a PrimeKG curation score: the fraction of mapped medications having a treatment relation with at least one recorded diagnosis and no contraindication relation with any recorded diagnosis. The highest-ranked $2{,}500$ admissions form $\mathcal{D}_{\mathrm{align}}$, selected from $260{,}705$ training admissions. Because PrimeKG does not cover every clinically valid medication use in hospital care, its relations are used only to identify high-confidence training examples rather than to define medication appropriateness exhaustively. Initialized from the multimodal checkpoint, CLiPS is fine-tuned on
$\mathcal{D}_{\mathrm{align}}$
using the same objective as Eq.~\ref{eq:clips_nll}. The architecture, vocabulary, and loss remain unchanged; only the supervision distribution differs.

\paragraph{Demographic-Constrained Decoding.}
\label{sec:decoding_constraint}
Context grounding and supervised fine-tuning shift the learned distribution, but neither guarantees that a hard demographic incompatibility will never be sampled. We therefore introduce a deterministic safeguard for diagnosis and procedure events that are incompatible with the patient's recorded age or sex, such as pregnancy-related diagnoses for patients recorded as male or neonatal diagnoses for adult patients. We construct an offline conflict dictionary over ICD-10-CM diagnosis and ICD-10-PCS procedure tokens. \texttt{Qwen3-4B} assists candidate-rule construction across both code systems~\cite{yang2025qwen3}. Its prompt is restricted to hard demographic incompatibilities rather than rare or low-probability associations. The resulting dictionary covers $1{,}191$ diagnosis and $400$ procedure tokens and $1{,}851$ invalid token--demographic pairs. It is compiled into a static lookup mask. Given a demographic prefix $\bm{g}_i$, CLiPS retrieves the allowed token set $\mathcal{A}(\bm{g}_i)\subseteq\mathcal{E}$. Because age and sex remain fixed within an admission, the allowed set is fixed throughout the generated trajectory. At each generation step, the model probabilities are masked and renormalized:
\begin{equation}
\label{eq:constrained_decoding}
\hat{p}_{\theta}
\left(
v
\mid
\bm{g}_i,\bm{c}_i,\hat{\bm{e}}^i_{<t}
\right)
=
\frac{
p_{\theta}
\left(
v
\mid
\bm{g}_i,\bm{c}_i,\hat{\bm{e}}^i_{<t}
\right)
\mathbb{I}\!\left[v\in\mathcal{A}(\bm{g}_i)\right]
}{
\sum_{v'\in\mathcal{A}(\bm{g}_i)}
p_{\theta}
\left(
v'
\mid
\bm{g}_i,\bm{c}_i,\hat{\bm{e}}^i_{<t}
\right)
}.
\end{equation}
The next event is sampled from $\hat{p}_{\theta}$, while tokens not covered by the conflict dictionary remain available.
This operation does not modify $\theta$; it truncates the support of an otherwise unchanged model distribution.

\section{Experiments}

\subsection{Experimental Setup}
\paragraph{Datasets.} We evaluate CLiPS on MIMIC-IV v2.2~\cite{johnson2023mimic}, extracting demographics, ICD-10-CM diagnoses, ICD-10-PCS procedures, ATC-mapped medications, laboratory tests, and associated clinical notes. Each hospital admission is serialized as an independent trajectory; admissions exceeding the model's structured-token budget are excluded. The final cohort contains $143{,}480$ patients and $322{,}103$ admissions, split by patient into training ($81\%$), validation ($9\%$), and test ($10\%$) sets to prevent leakage.

\paragraph{Baselines.}
Most earlier patient generators focus on diagnosis sequences or a limited subset of the EHR. We therefore compare CLiPS with ETHOS~\cite{renc2024zero} and Coogee~\cite{zhou2026coogee}, the closest autoregressive models that jointly generate heterogeneous event types, including diagnoses, procedures, medications, and laboratory events. Coogee is evaluated both before and after its post-hoc language-model audit using \texttt{Qwen3-4B}. Real test admissions are reported as an empirical reference.

\paragraph{Evaluation Protocol.}
To avoid circularity, no alignment signal serves as the sole evidence for improvement in its corresponding dimension. Context grounding is measured by admission-level F1 between generated and recorded diagnosis categories, including a variant that excludes categories explicitly named in the context. Diagnosis--treatment coherence is evaluated using medication-to-diagnosis clean-supported rate, treatment-omission rate, and zero-coverage visit rate. We use three LLM judges: \texttt{gemini-3.5-flash-lite}, \texttt{kimi-k2.5}, and \texttt{deepseek-v4-pro}. Demographic validity is measured by the dictionary-covered conflict rate and the broader judge-flagged visit rate. LLM judgments are checked against blinded medical review. We additionally report trajectory length and unigram, bigram, and DimWise $R^2$ for distributional realism, and MIA accuracy/F1 and AIA F1 for measured privacy risk.

\paragraph{Implementation Details.}
CLiPS is implemented in PyTorch 2.8.0 and trained on a single NVIDIA H200 GPU. The event decoder has 6 layers, hidden size 384, 6 attention heads, 2 key-value heads, and a total context length of $2{,}048$ positions. Clinical text is truncated to 128 tokens, encoded by a frozen \texttt{Bio\_ClinicalBERT}, and mapped into the decoder space by the trainable residual adapter. We use AdamW, weight decay $0.1$, peak learning rate $3\times10^{-4}$ and batch size 32. Multimodal training runs for up to 200 epochs, followed by 3 SFT epochs. Trajectories are sampled with nucleus probability $0.98$ and temperature $1.0$.

\begin{table}[t]
\centering
\small
\setlength{\tabcolsep}{3.5pt}
\caption{\textbf{Patient-context grounding.} Admission-level F1 between generated diagnosis categories and those recorded in the held-out structured diagnosis tables, which are neither supplied to the generator nor derived from context extraction. \emph{Excl.\ context-named} removes categories mapped from the target context from both sets. The three text interventions use the same checkpoint and demographic prefix; other-patient contexts are matched on age, sex, and context length.}
\begin{tabular}{@{}lcc@{}}
\toprule
& \multicolumn{2}{c}{Agreement with recorded diagnoses (F1)} \\
\cmidrule(lr){2-3}
\textbf{Text input / model}
& \textbf{All categories}
& \shortstack{\textbf{Excl.\ context-}\\\textbf{named}} \\
\midrule
\rowcolor{gray!20} 
\shortstack{Context-only mapping\\(no generation)} & 0.333 & --- \\ \midrule
Correct context              & \textbf{0.284} & \textbf{0.166} \\
Other-patient context      & 0.092 & 0.060 \\
Empty context                & 0.059 & 0.041 \\
\midrule
Event-only model             & 0.101 & 0.066 \\
\midrule
Correct $-$ other patient
& \textbf{+0.192}
& \textbf{+0.106} \\
\bottomrule
\end{tabular}
\label{tab:context_grounding}
\end{table}

\begin{table}[t]
\centering
\small
\caption{\textbf{Medication-to-diagnosis support.}
Visit-level clean-supported percentages on the common blinded cohort. A medication is clean-supported when at least one listed diagnosis supports it and none definitely contradicts it. Brackets give 95\% visit-bootstrap CIs; bold denotes the best synthetic result.}
\label{tab:coherence_support}
\begin{tabular}{lccc}
\toprule
\textbf{Method}
& \textbf{Gemini}
& \textbf{Kimi}
& \textbf{DeepSeek} \\
\midrule
\textit{Real (Reference)}
& \shortstack{\textit{45.5}\\{\scriptsize\textit{[43.2, 47.9]}}}
& \shortstack{\textit{66.4}\\{\scriptsize\textit{[64.0, 68.8]}}}
& \shortstack{\textit{50.4}\\{\scriptsize\textit{[47.9, 52.8]}}} \\
\midrule
ETHOS
& \shortstack{26.9\\{\scriptsize[24.1, 29.7]}}
& \shortstack{47.2\\{\scriptsize[43.6, 50.7]}}
& \shortstack{31.5\\{\scriptsize[28.5, 34.6]}} \\
Coogee (raw)
& \shortstack{30.7\\{\scriptsize[28.0, 33.6]}}
& \shortstack{47.8\\{\scriptsize[44.4, 51.3]}}
& \shortstack{36.3\\{\scriptsize[33.3, 39.5]}} \\
Coogee (audited)
& \shortstack{30.9\\{\scriptsize[28.2, 33.6]}}
& \shortstack{50.6\\{\scriptsize[47.2, 53.9]}}
& \shortstack{36.2\\{\scriptsize[33.1, 39.3]}} \\
\midrule
\textbf{CLiPS (Ours)}
& \shortstack{\textbf{34.1}\\{\scriptsize\textbf{[31.4, 36.9]}}}
& \shortstack{\textbf{53.1}\\{\scriptsize\textbf{[50.0, 56.1]}}}
& \shortstack{\textbf{38.3}\\{\scriptsize\textbf{[35.5, 41.2]}}} \\
\bottomrule
\end{tabular}
\end{table}

\subsection{Results}

\paragraph{Patient-context grounding.}
A simulator that genuinely uses patient context should reproduce a patient's recorded diagnoses more closely when given that patient's own clinical context than when given another patient's. We test this on $1{,}000$ held-out admissions by fixing the model checkpoint, demographic prefix, and sampling seed and varying only the text input. Generated diagnosis categories are compared with ICD-10-CM codes recorded for that admission, which are not supplied as conditioning input. The matched other-patient context is the primary reference: the same model generates for the same target admission using context donated by a different patient matched on age, sex, and context length. Thus, any advantage cannot be explained from visible demographic or length cues.
As shown in Table~\ref{tab:context_grounding}, correct context raises mean Recorded-Dx F1 from $0.092$ to $0.284$ (paired $\Delta = 0.192$, $95\%$ CI $[0.180, 0.205]$), with higher F1 for $752$ cases and lower F1 for $112$. Because past medical history may explicitly name chronic conditions that also appear in the structured record, part of this agreement is expected without any clinical inference. We therefore repeat the comparison after removing context-named categories from both the generated and the recorded set. The advantage persists at $0.166$ versus $0.060$ ($\Delta = 0.106$, $95\%$ CI $[0.095, 0.117]$), showing that direct concept reproduction alone does not explain the gain. The context-only mapping reaches $0.333$, providing a non-generative reference for diagnostic information directly recoverable from the text. Context quality also matters: empty context yields $0.059$ and matched other-patient context yields $0.092$, both below the $0.101$ of the event-only model. These results show that correct context shifts generated trajectories toward the target patient's held-out diagnosis record, whereas absent or unrelated context fails to provide the same patient-specific grounding.

\begin{table}[tb]
\centering
\small
\caption{\textbf{Diagnosis-to-medication coverage.}
Omission is the visit-level rate of treatment-warranting diagnoses without a plausible medication; zero coverage is the rate of eligible visits in which none receives a plausible medication.
Both are assessed by DeepSeek. Warranted Dx describes the denominator. Brackets denote 95\% visit-bootstrap CIs; bold marks the best synthetic result.}
\label{tab:coherence_coverage}
\begin{tabular}{@{}lccc@{}}
\toprule
\textbf{Method}
& \shortstack{\textbf{Warranted}\\\textbf{Dx}}
& \textbf{Omission} $\downarrow$
& \shortstack{\textbf{Zero-Coverage}\\\textbf{Visits} $\downarrow$} \\
\midrule
\textit{Real (Reference)}
& \shortstack{\textit{59.3}\\{\scriptsize\textit{[57.3, 61.4]}}}
& \shortstack{\textit{23.5}\\{\scriptsize\textit{[21.1, 26.1]}}}
& \shortstack{\textit{2.3}\\{\scriptsize\textit{[0.7, 4.3]}}} \\
\midrule
ETHOS
& \shortstack{54.8\\{\scriptsize[52.1, 57.5]}}
& \shortstack{50.4\\{\scriptsize[46.3, 54.4]}}
& \shortstack{20.7\\{\scriptsize[15.9, 25.4]}} \\
Coogee (raw)
& \shortstack{62.3\\{\scriptsize[59.6, 65.0]}}
& \shortstack{43.7\\{\scriptsize[39.9, 47.7]}}
& \shortstack{15.0\\{\scriptsize[11.1, 19.2]}} \\
Coogee (audited)
& \shortstack{63.8\\{\scriptsize[61.4, 66.2]}}
& \shortstack{42.9\\{\scriptsize[39.0, 46.8]}}
& \shortstack{16.2\\{\scriptsize[12.2, 20.3]}} \\
\midrule
\textbf{CLiPS (Ours)}
& \shortstack{60.1\\{\scriptsize[57.3, 62.9]}}
& \shortstack{\textbf{36.5}\\{\scriptsize\textbf{[33.0, 40.1]}}}
& \shortstack{\textbf{10.3}\\{\scriptsize\textbf{[6.7, 14.2]}}} \\
\bottomrule
\end{tabular}
\end{table}

\paragraph{Diagnosis--treatment coherence.}
Diagnosis--treatment coherence has two complementary directions: prescribed medications should be supported by a recorded diagnosis without a definite conflict, and diagnoses that ordinarily warrant pharmacological treatment should receive a plausible medication. We evaluate both directions on the same frozen, blinded cohort using clinical-knowledge judges independent of the PrimeKG relations used for SFT curation. 
For medication-to-diagnosis support (Table~\ref{tab:coherence_support}), all three judges rank real visits first and CLiPS highest among the simulators. CLiPS achieves clean-supported rates of 34.1\%, 53.1\%, and 38.3\%, compared with 30.9\%, 50.6\%, and 36.2\% for audited Coogee. Although the gains over Coogee are consistent across judges, most paired confidence intervals include zero; the gains over ETHOS exclude zero under all three judges. 
The diagnosis-to-medication evaluation provides clearer evidence of improved treatment coverage (Table~\ref{tab:coherence_coverage}). CLiPS reduces the omission rate to 36.5\%, with significant paired reductions relative to audited Coogee ($\Delta=-6.3$ percentage points, 95\% CI $[-11.7,-1.2]$), raw Coogee ($-7.3$, $[-12.4,-1.9]$), and ETHOS ($-13.9$, $[-19.4,-8.4]$). It also reduces zero-coverage visits to 10.3\%, compared with 15.0--20.7\% for the baselines. Real visits remain better, with a 23.5\% omission rate and 2.3\% zero-coverage visits. Overall, CLiPS provides clear evidence of improved treatment coverage and consistent, but weaker, evidence of improved diagnosis-supported prescribing among the autoregressive patient simulators.

\begin{table}[t]
\centering
\small
\caption{\textbf{Demographic compatibility.} Both metrics are diagnosis-only. Judge-flagged visits contain at least one potentially age- or sex-incompatible ICD-10-CM diagnosis identified by LLM judge; rule-conflict visits contain at least one diagnosis prohibited by the deterministic decoding rules. Bold marks the best result.}
\label{tab:demo-validity}
\begin{tabular}{lcc}
\toprule
\textbf{Method}
& \textbf{Judge-Flagged Visits} $\downarrow$
& \textbf{Rule Conflict} $\downarrow$ \\
\midrule
\textit{Real (Reference)} & \textit{0.2\%} & \textit{0.0\%} \\ \midrule
ETHOS            & 8.1\% & 5.4\% \\
Coogee (raw)       & 8.6\% & 7.3\% \\
Coogee (audited)   & 7.7\% & 6.5\% \\ \midrule
\textbf{CLiPS (Ours)}    & \textbf{1.5\%} & \textbf{0.0\%} \\
\bottomrule
\end{tabular}
\end{table}

\paragraph{Demographic validity.}
Table~\ref{tab:demo-validity} evaluates diagnosis-level demographic validity using two complementary checks: a broader source-blinded judge assessment and an exact check of diagnosis conflicts covered by our deterministic rule set. CLiPS reduces the judge-flagged visit rate to $1.5\%$ (95\% CI $[0.6,2.7]$), compared with $7.7\%$ for audited Coogee, $8.6\%$ for raw Coogee, and $8.1\%$ for ETHOS, although it remains above the $0.2\%$ real-data reference. For rule-covered diagnosis incompatibilities, CLiPS achieves a zero-conflict rate, whereas the synthetic comparators range from $5.4\%$ to $7.3\%$. This zero is guaranteed by the decoding mask rather than learned by the generator. The remaining judge-flagged visits therefore reflect potential diagnosis incompatibilities outside the predefined rules, not failures of their deterministic enforcement. Overall, CLiPS exactly prevents the targeted diagnosis conflicts and substantially reduces broader potential age- or sex-incompatible diagnoses.

\paragraph{Medical review of LLM judgments.}
We next examine whether the LLM evaluators agree with medical review. A medically trained reviewer, blinded to the generating method and judge outputs, assessed 150 medications from 134 visits, with each medication evaluated against the visit's complete diagnosis set. To measure reviewer consistency, 30 examples were repeated under different identifiers and placed elsewhere in the review set without informing the reviewer. Clean-Supported decisions agreed with the reviewer in 76.0\% of cases for Gemini ($\kappa=0.432$; 95\% visit-cluster CI, 0.267--0.578), 61.3\% for Kimi ($\kappa=0.241$), and 62.0\% for DeepSeek ($\kappa=0.211$). The reviewer gave the same label on 86.7\% of the repeated examples ($\kappa=0.701$). In a separate demographic review, the reviewer confirmed 76 of 100 diagnoses flagged by Gemini, found no conflict among 44 sampled plausible controls, and gave the same label on all 25 repeated examples. These findings show that the judges agree with medical review imperfectly but meaningfully. We did not ask the reviewer to assess treatment omission because deciding whether a diagnosis should have received medication requires a separate, more detailed review of each record.

\begin{table*}[ht]
\centering
\small
\caption{\textbf{Statistical Realism and Privacy Risk.}
Trajectory length is reported as the median event-token count with IQR. Distributional agreement is measured by unigram, bigram, and DimWise $R^2$; privacy risk is measured by membership-inference (MIA) and attribute-inference (AIA) attacks.}
\label{tab:realism_privacy}
\begin{tabular}{l c ccc cc}
\toprule
& 
& \multicolumn{3}{c}{\textbf{Distributional Realism ($R^2 \uparrow$)}} 
& \multicolumn{2}{c}{\textbf{Privacy Risk}} \\
\cmidrule(lr){3-5} \cmidrule(lr){6-7}
\textbf{Model}
& \textbf{Trajectory Length (Median, IQR)}
& \textbf{Unigram} 
& \textbf{Bigram} 
& \textbf{DimWise} 
& \textbf{MIA (Acc.\,/\,F1)}
& \textbf{AIA (F1)} \\
\midrule
\textit{Real (Reference)} 
& \textit{200 (94--403)}
& \textit{1.000}
& \textit{1.000}
& \textit{1.000}
& -- 
& -- \\ 
\midrule
ETHOS   & 166 (69--351)  & 0.992 & 0.952 & 0.991 & 0.502 / 0.502 & 0.137 \\
Coogee (raw)   & 161 (63--355)  & 0.995 & 0.984 & 0.987 & 0.502 / 0.495 & 0.129 \\
Coogee (audited) & 225 (121--426) & {0.996} & {0.984} & {0.992} & 0.503 / 0.495 & 0.139 \\ 
\midrule
\textbf{CLiPS (Ours)} 
& {211 (95--429)} 
& 0.993
& 0.979 
& 0.987 
& {0.498 / 0.492} 
& {0.129} \\
\bottomrule
\end{tabular}
\end{table*}

\paragraph{Distributional realism and privacy.}
Table~\ref{tab:realism_privacy} examines whether improving patient-level clinical faithfulness compromises population-level realism or measured privacy. CLiPS generates trajectories with a median length of 211 event tokens, close to 200 in the real test cohort, indicating that text conditioning and clinically guided SFT do not collapse or substantially inflate sequence length. It also maintains strong distributional agreement, with unigram, bigram, and DimWise $R^2$ values of $0.993$, $0.979$, and $0.987$, respectively. Coogee performs slightly better on some of these aggregate measures, yet CLiPS achieves stronger patient-context grounding, treatment coverage, and demographic validity. This contrast reinforces that population-level distributional realism alone does not establish patient-level clinical faithfulness.
CLiPS also exhibits privacy-attack performance comparable to the synthetic baselines. Its MIA accuracy and F1 are $0.498$ and $0.492$, respectively, remaining near random guessing, while its AIA F1 of $0.129$ matches the lowest value among the compared methods. Under these measured attacks, incorporating clinical-text conditioning and clinically guided SFT therefore does not produce evidence of increased privacy leakage.

\begin{table}[t]
\centering
\small
\setlength{\tabcolsep}{2.8pt}
\caption{\textbf{Ablation study.}
RD-F1 is recorded-diagnosis F1 on the same 1,000 target admissions; CS reports Gemini results from a separate ablation run, OM is the omission rates with DeepSeek, and JFV is the Gemini judge-flagged visit rate.}
\label{tab:ablation}
\begin{tabular}{@{}lcccc@{}}
\toprule
\textbf{Variant}
& \textbf{RD-F1} $\uparrow$
& \textbf{CS } $\uparrow$
& \textbf{OM }$\downarrow$
& \textbf{JFV } $\downarrow$ \\
\midrule
\textbf{CLiPS (Full)}
 & \textbf{0.284} & \textbf{32.9} & \textbf{36.5} & \textbf{1.54} \\ \midrule

w/o demographic mask
& 0.273 & 31.0 & 37.5 & 5.56 \\

w/o mask and SFT
& 0.268 & 29.7 & 39.6 & 5.87 \\

w/o mask, SFT, text
 & 0.101 & 29.2 & 43.7 & 8.62 \\
\bottomrule
\end{tabular}
\end{table}

\paragraph{Ablation study.}
Table~\ref{tab:ablation} removes the three CLiPS components cumulatively to examine their distinct roles. Removing the demographic mask lowers RD-F1 from $0.284$ to $0.273$ and increases judge-flagged visit rate from $1.54\%$ to $5.56\%$. Removing SFT in addition to the mask further lowers RD-F1 to $0.268$, reduces the clean-supported rate from $31.0\%$ to $29.7\%$, and increases omission from $37.5\%$ to $39.6\%$. Finally, replacing the text-conditioned model with the separately trained event-only variant causes the largest reduction in RD-F1, from $0.268$ to $0.101$, and further increases omission and judge-flagged visits. These results support the complementary roles for the three components: text conditioning provides the largest gain in patient-context grounding, SFT improves diagnosis--treatment coherence, and deterministic masking controls demographic conflicts.

\begin{figure}[t]
\centering
\includegraphics[width=0.99\linewidth,keepaspectratio]{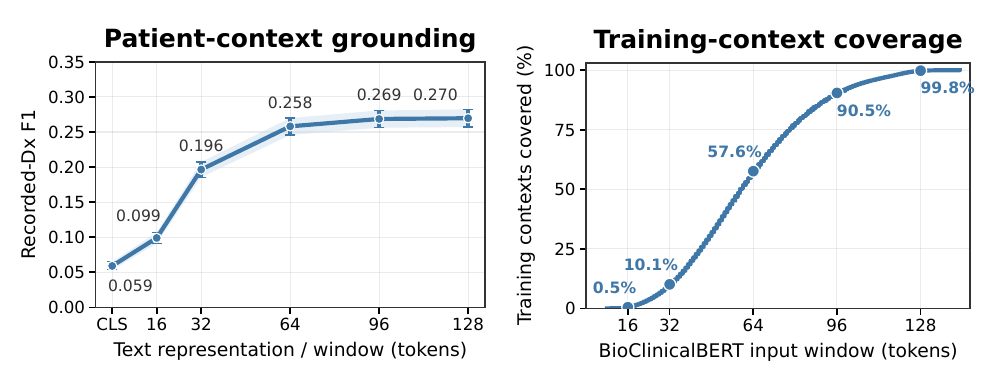}
\caption{\textbf{Clinical-text conditioning and window sensitivity.} \emph{Left:} Mean admission-level Recorded-Dx F1. \emph{Right:} Percentage of extracted training contexts fully contained within each BioClinicalBERT input window. Window-sweep variants are generated without the decoding mask, so values are comparable across windows but not directly to Table~\ref{tab:context_grounding}.}
\label{fig:prefix_window_grounding_performance}
\end{figure}

\paragraph{Clinical-text conditioning and window sensitivity.}
We examine two design choices: whether clinical-text conditioning should preserve token-level states and how much text context the token-prefix model requires, as shown in Figure~\ref{fig:prefix_window_grounding_performance}. A separately trained \texttt{[CLS]}-conditioned variant, which receives the same 128-token input but represents it using a single pooled state, achieves a Recorded-Dx F1 of $0.059$, compared with $0.270$ for the 128-token prefix model. This substantial difference supports preserving token-level representations for patient-context grounding. Across token-prefix window settings, F1 increases from $0.099$ at 16 tokens to $0.258$ at 64 tokens and plateaus at $0.269$--$0.270$ for 96--128 tokens. Although increasing the window from 96 to 128 tokens yields only a $0.001$ difference, it increases the proportion of fully retained training contexts from $90.5\%$ to $99.8\%$. We therefore select 128 tokens as the operating point.

\section{Conclusion}
We presented CLiPS, a generator-level alignment framework for clinically faithful autoregressive patient simulation. CLiPS improves patient-context agreement and treatment coverage, substantially reduces age- and sex-incompatible diagnoses, and maintains strong distributional realism without evidence of increased leakage under the measured privacy attacks. 
Patient-level faithfulness can therefore be improved within the generator rather than only through post-hoc selection---a necessary, although not sufficient, foundation for prospective patient simulation in future digital health twins.
Our evaluation remains limited to selected auditable dimensions on a single EHR dataset, and the LLM-based assessments show informative but imperfect agreement with medical review. Future work should validate CLiPS across institutions and extend alignment to temporal dependencies, multimorbidity, and interventional validity.

\bibliography{aaai2027}

\clearpage
\appendix
\renewcommand{\thefigure}{S\arabic{figure}}
\setcounter{figure}{0}
\renewcommand{\thetable}{S\arabic{table}}
\setcounter{table}{0}



\begin{table*}[htb]
\centering
\caption{\textbf{Characteristics of the final MIMIC-IV cohort used in CLiPS.} Patients were split at the patient level, while each eligible hospital admission was modeled as an independent visit-level sequence. }
\label{tab:cohort}
\resizebox{\textwidth}{!}{%
\begin{tabular}{@{}llcccc@{}}
\toprule
&  & \textbf{Train} & \textbf{Validation} & \textbf{Test} & \textbf{Total} \\ \midrule
\multirow{3}{*}{\textbf{Sample size, n}}
& Patients & 116,219 (81.0\%) & 12,913 (9.0\%) & 14,348 (10.0\%) & 143,480 \\
& Eligible admissions & 260,705 & 29,146 & 32,252 & 322,103 \\
& Structured tokens & 89,214,522 & 9,945,074 & 10,923,354 & 110,082,950 \\ \midrule
\textbf{Age in years, mean (std)} & - & 59.61 (19.23) & 59.93 (19.12) & 59.57 (19.18) & 59.64 (19.22) \\ \midrule
\multirow{2}{*}{\textbf{Gender, n (\%)}}
& Female & 59,926 (51.6\%) & 6,638 (51.4\%) & 7,329 (51.1\%) & 73,893 (51.5\%) \\
& Male & 56,293 (48.4\%) & 6,275 (48.6\%) & 7,019 (48.9\%) & 69,587 (48.5\%) \\ \midrule
\multirow{6}{*}{\textbf{Ethnicity, n (\%)}}
& White & 79,571 (68.5\%) & 8,910 (69.0\%) & 9,804 (68.3\%) & 98,285 (68.5\%) \\
& Black & 13,875 (11.9\%) & 1,539 (11.9\%) & 1,748 (12.2\%) & 17,162 (12.0\%) \\
& Hispanic/South American & 5,771 (5.0\%) & 630 (4.9\%) & 731 (5.1\%) & 7,132 (5.0\%) \\
& Asian & 4,207 (3.6\%) & 462 (3.6\%) & 545 (3.8\%) & 5,214 (3.6\%) \\
& Other & 5,018 (4.3\%) & 514 (4.0\%) & 573 (4.0\%) & 6,105 (4.3\%) \\
& Unknown & 7,777 (6.7\%) & 858 (6.6\%) & 947 (6.6\%) & 9,582 (6.7\%) \\ \midrule
\multirow{5}{*}{\textbf{Marital status, n (\%)}}
& Married & 51,808 (44.6\%) & 5,921 (45.9\%) & 6,340 (44.2\%) & 64,069 (44.7\%) \\
& Single & 39,674 (34.1\%) & 4,253 (32.9\%) & 4,919 (34.3\%) & 48,846 (34.0\%) \\
& Widowed & 11,767 (10.1\%) & 1,340 (10.4\%) & 1,491 (10.4\%) & 14,598 (10.2\%) \\
& Divorced & 7,726 (6.6\%) & 844 (6.5\%) & 984 (6.9\%) & 9,554 (6.7\%) \\
& Unknown & 5,244 (4.5\%) & 555 (4.3\%) & 614 (4.3\%) & 6,413 (4.5\%) \\
\bottomrule
\end{tabular}%
}
\end{table*}

\begin{table*}[htb]
\caption{\textbf{Comprehensive Vocabulary Taxonomy for CLiPS.}}
\label{tab:taxonomy}
\centering
\resizebox{0.99\textwidth}{!}{%
\begin{tabular}{lcl}
\toprule
\textbf{Semantic Group} & \textbf{Token Count} & \textbf{Tokenization Logic \& Examples} \\
\midrule
\multicolumn{3}{@{}l}{\textit{Static Patient Demographics}} \\
\cmidrule{1-3}
Age Cohorts        & 17 & Quantized into uniform 5-year spans (e.g., \texttt{AGE\_15\_20\_years} to \texttt{AGE\_95\_100\_years}). \\
Biological Sex     & 2  & Deterministic binary encoding (\texttt{SEX\_M}, \texttt{SEX\_F}). \\
Race / Ethnicity   & 6  & Mapped to standard demographic categories (e.g., \texttt{RACE\_ASIAN}, \texttt{RACE\_HISPANIC}). \\
Marital Status     & 5  & Social history indicators (e.g., \texttt{MARITAL\_STATUS\_MARRIED}, \texttt{MARITAL\_STATUS\_SINGLE}). \\
Admission Year     & 16 & Temporal anchoring for the patient's initial record (\texttt{YEAR\_2005} to \texttt{YEAR\_2020}). \\
\midrule
\multicolumn{3}{@{}l}{\textit{Longitudinal Medical Events}} \\
\cmidrule{1-3}
Diagnoses          & 17,886 & Standardized ICD-10-CM vocabulary (legacy ICD-9 codes are mapped to unified ICD-10 tokens). \\
Procedures         & 10,481 & Inpatient surgical and medical procedures encoded via the ICD-10-PCS system. \\
Medications        & 1,131  & Therapeutic agents mapped to Anatomical Therapeutic Chemical (ATC) classifications. \\
Lab Identifiers    & 452    & Distinct biochemical and hematological test markers (e.g., \texttt{LAB\_Glucose\_mg/dL}). \\
Lab Quantizations  & 10     & Quantized measurement deciles (\texttt{\_Q1} to \texttt{\_Q10}) mapping continuous values to discrete tokens. \\
Mortality          & 1      & Explicit \texttt{DEATH} boundary token indicating an in-hospital mortality event. \\
\midrule
\multicolumn{3}{@{}l}{\textit{Trajectory Control \& Temporal Dynamics}} \\
\cmidrule{1-3}
Temporal Gaps      & 13 & Discretized interval bins capturing intra-visit sequence dynamics (e.g., \texttt{<=5m}, \texttt{1d-3d}). \\
Structural Markers & 5  & Architectural tokens defining sequence boundaries (e.g., \texttt{START\_RECORD}, \texttt{END\_VISIT}). \\
\midrule
\textbf{Global Vocabulary} ($\mathcal{E}$) & \textbf{30,025} & \textbf{Total unique atomic tokens modeled by the autoregressive framework.} \\
\bottomrule
\end{tabular}%
}
\end{table*}

\begin{table*}[htb]
\centering
\caption{\textbf{Architecture and parameter breakdown of CLiPS.}
The structured-event decoder uses a 30,025-token atomic vocabulary and frozen semantic embeddings, while clinical context is encoded by a frozen BioClinicalBERT encoder and mapped into the decoder
space through a trainable text adapter and shared semantic/text projection. The model contains 155.0M unique parameters, of which 23.6M are trainable and 131.4M are frozen. The output layer is tied to the token embedding matrix and is not double-counted.}
\label{tab:architecture}
\begin{tabular}{lcrrr}
\toprule
\textbf{Hyperparameter} & \textbf{Value} & \textbf{Params} & \textbf{Trainable} & \textbf{Frozen} \\
\midrule
Vocab size        & 30,025 & -- & -- & -- \\
Total context length & 2,048 & -- & -- & -- \\
Max clinical-text tokens & 128 & -- & -- & -- \\
Max structured-code tokens & 1,920 & -- & -- & -- \\
Code embedding dim & 384 & -- & -- & -- \\
Clinical text hidden dim & 768 & -- & -- & -- \\
Hidden dim        & 1,024 & -- & -- & -- \\
Decoder layers    & 6 & -- & -- & -- \\
Attention heads   & 6 & -- & -- & -- \\
Key/Value heads   & 2 & -- & -- & -- \\
Batch size        & 32 & -- & -- & -- \\
Text encoder      & BioClinicalBERT & -- & -- & -- \\
\midrule
\multicolumn{5}{l}{\textbf{Parameter breakdown}} \\
\midrule
Token Embeddings & [30,025 $\times$ 384] & 11,529,600 & 11,529,600 & 0 \\
Semantic Embeddings & [30,025 $\times$ 768] & 23,059,200 & 0 & 23,059,200 \\
Semantic/Text Projection & [768 $\times$ 384] & 294,912 & 294,912 & 0 \\
RMSNorm & [384] & 384 & 384 & 0 \\
alpha\_s & -- & 1 & 1 & 0 \\
DecoderBlock (6 $\times$) & $n_{\text{embd}}=384, n_{\text{hid}}=1024, n_{\text{heads}}=6$ & 9,441,792 & 9,441,792 & 0 \\
Final norm & [384] & 384 & 384 & 0 \\
Output Layer & tied to token embeddings & 0 & 0 & 0 \\
BioClinicalBERT Encoder & 12-layer BERT, hidden dim 768 & 108,310,272 & 0 & 108,310,272 \\
Text Adapter & [768 $\rightarrow$ 1,536 $\rightarrow$ 768] + LayerNorm & 2,363,136 & 2,363,136 & 0 \\
\midrule
\textbf{Total} & -- & \textbf{154,999,681} & \textbf{23,630,209} & \textbf{131,369,472} \\
\bottomrule
\end{tabular}
\end{table*}

\end{document}